\documentclass[conference]{IEEEtran}
\IEEEoverridecommandlockouts
\usepackage{cite}
\usepackage{amsmath,amssymb,amsfonts}
\usepackage{graphicx}
\usepackage{booktabs}
\usepackage{multirow}
\usepackage[table]{xcolor}
\usepackage[hidelinks]{hyperref}

\graphicspath{{figures/}}

\newcommand{\paperfigure}[2]{%
  \vbox to #2{\vfil\hbox to \columnwidth{\hfil
    \IfFileExists{#1}{\includegraphics[width=\columnwidth,height=#2,keepaspectratio]{#1}}{%
      \fbox{\parbox[c][\dimexpr#2-2\fboxsep-2\fboxrule\relax][c]{\dimexpr\columnwidth-2\fboxsep-2\fboxrule\relax}{\centering Missing original figure\\\texttt{\detokenize{#1}}}}}%
    \hfil}\vfil}%
}

\newcommand{\rsa}{\operatorname{RSA}}
\newcommand{\spear}{\rho_{\mathrm{S}}}
\newcommand{\corr}{\operatorname{corr}}
\newcommand{\train}{\mathcal{T}}

\newcommand{\pres}{\mathcal{L}_{\mathrm{pres}}}

\title{Transferring EEG-Aligned Visual Geometry \\to Unseen Concepts%
\thanks{This work was partly supported by the Institute of Information \& Communications Technology Planning \& Evaluation (IITP) grant funded by the Korea government (MSIT) (No. RS-2019-II190079, Artificial Intelligence Graduate School Program (Korea University)) and the National Research Foundation of Korea (NRF) grant funded by the Korea government (MSIT) (No. RS-2026-25608054, Development of Agentic Brain-To-Speech Technology Based on a Neural Foundation Model).}}

\author{
\IEEEauthorblockN{Jung-Sun Lee}
\IEEEauthorblockA{\textit{Dept. of Artificial Intelligence}\\
\textit{Korea University}\\
Seoul, Republic of Korea\\
jungsun\_lee@korea.ac.kr}
\and
\IEEEauthorblockN{Ha-Na Jo}
\IEEEauthorblockA{\textit{Dept. of Artificial Intelligence}\\
\textit{Korea University}\\
Seoul, Republic of Korea\\
hn\_jo@korea.ac.kr}
\and
\IEEEauthorblockN{Seung-Han Kim}
\IEEEauthorblockA{\textit{Dept. of Artificial Intelligence}\\
\textit{Korea University}\\
Seoul, Republic of Korea\\
s\_h\_kim@korea.ac.kr}}

\begin{document}
\maketitle

\begin{abstract}
Neural supervision can reshape visual representations to align with human neural responses, but generalization to unseen concepts remains unclear. We investigate this by adapting the representational geometry of frozen visual encoders to electroencephalogram (EEG) responses. Residual bottleneck adapters are trained on cached CLIP, SigLIP, and DINOv3 features while visual backbones and EEG preprocessing remain fixed. Supervision matches pairwise concept similarities rather than predicting EEG signals, and adapters require only images at inference. Evaluation on THINGS-EEG2 uses concepts and images held out from adapter training. A combined mean-squared-error and correlation objective increases held-out Spearman representational similarity from 0.159 to 0.271 for CLIP and from 0.116 to 0.250 for SigLIP. DINOv3 improves from 0.094 to 0.144, with positive gains across all five folds, though it remains below the vision-language encoders. Permuting EEG concept correspondence during training and validation largely eliminates gains on correctly paired test concepts. For CLIP, layerwise analysis reveals the largest gains in the 100–200 ms EEG window at transformer block L9. Loss comparisons reveal a trade-off between neural alignment and preservation of original visual geometry. Together, these findings demonstrate that EEG-guided geometric adaptation improves neural alignment on unseen concepts across diverse visual encoders without requiring EEG at inference or changing the pretrained visual backbones.
\end{abstract}


\section{INTRODUCTION}
Vision-language models (VLMs), such as Contrastive Language--Image Pre-training (CLIP), learn transferable image representations from image--text supervision~\cite{radford2021clip}. Learned representations also support gesture recognition and frequency-consistent audio synthesis~\cite{lee2006gesture,kim2021fregan}. Visual encoders span language-supervised SigLIP and self-supervised DINOv3, while self-supervised representations also support hierarchical speech synthesis~\cite{zhai2023sigmoid,simeoni2025dinov3,lee2022hierspeech}. However, recognition transfer does not establish whether visual representations reflect neural similarity structure.

Electroencephalogram (EEG) image decoding identifies visual stimuli through cross-modal representation learning~\cite{song2025recognizing}. EEG representations also support imagined speech decoding and mental imagery classification~\cite{lee2021decoding,ahn2023multiscale}. Representational similarity analysis (RSA) instead compares stimulus relationships across representations of different dimensionalities~\cite{kriegeskorte2008rsa}. This enables comparisons between visual embeddings and neural responses without requiring direct correspondence between feature dimensions. Relational brain representations have also been used for mild cognitive impairment identification and autism diagnosis~\cite{yu2019weighted,zhao2020diagnosis}.

Neural supervision has regularized visual representations through pairwise neural similarities and informed object classification using human brain activity~\cite{li2019learning}. Related brain--computer interface studies examine diverse paradigms and EEG-based voice reconstruction~\cite{jeong2022competition,lee2023voicereconstruction}. ReAlnet aligns visual models with human EEG through multi-layer image-to-brain encoding~\cite{lu2026realnet}. These approaches motivate examining neural relationships as supervision beyond the direct prediction of brain responses. In speech synthesis, structured representations also enable explicit control over emotional style and intensity~\cite{cho24_interspeech}.

Adaptation methods extend pretrained models to new domains, including diffusion-based voice conversion for unseen speakers~\cite{choi2023diffhiervc}. CLIP-Adapter uses bottleneck transformations for visual recognition~\cite{gao2024clipadapter}. Hierarchical speech representations further enable zero-shot synthesis~\cite{lee2025hierspeechpp}. Prior work has aligned visual representations with human similarity judgments while preserving visual geometry~\cite{muttenthaler2023improving}. Other recent speech studies have also addressed robust voice conversion and emotion-controllable synthesis~\cite{choi2024dddmvc,cho2025emosphere++}.

Unlike decoding or synthesis, we match EEG concept similarities rather than predict neural responses or reconstruct stimuli. We freeze visual backbones and EEG representations, training residual bottleneck adapters. This tests whether similarity structure transfers to unseen concepts using images at inference. We evaluate geometry transfer, alignment losses, concept permutation, and layerwise and temporal effects on THINGS-EEG2, derived from THINGS~\cite{gifford2022things,hebart2019things}. Unseen means exclusion from adapter training, not necessarily backbone pretraining. With one image per concept, generalization concerns held-out concepts rather than exemplar invariance.

\begin{table*}[t]
\centering
\caption{Ablation study of geometry-alignment losses across three visual encoders. Results are reported as means over five concept folds, with standard deviations shown where available. Bold values indicate the best adapted results.}
\label{tab:loss}
\footnotesize
\renewcommand{\arraystretch}{1.15}
\setlength{\tabcolsep}{4pt}
\resizebox{\textwidth}{!}{%
\begin{tabular}{@{}lccccccccc@{}}
\toprule
\multirow{2}{*}{Method}
& \multicolumn{3}{c}{CLIP ViT-B/16~\cite{radford2021clip}}
& \multicolumn{3}{c}{SigLIP~\cite{zhai2023sigmoid}}
& \multicolumn{3}{c}{DINOv3 ViT-B/16~\cite{simeoni2025dinov3}} \\
\cmidrule(lr){2-4}
\cmidrule(lr){5-7}
\cmidrule(lr){8-10}
& RSA & $\Delta$RSA & Geom. Pres.
& RSA & $\Delta$RSA & Geom. Pres.
& RSA & $\Delta$RSA & Geom. Pres. \\
\midrule
Baseline
& 0.159 $\pm$ 0.036 & 0 & 1.000
& 0.116 $\pm$ 0.058 & 0 & 1.000
& 0.094 $\pm$ 0.021 & 0 & 1.000 \\

+ $\mathcal{L}_{\mathrm{MSE}}$
& 0.196 $\pm$ 0.051 & +0.037 $\pm$ 0.021 & \textbf{0.939 $\pm$ 0.012}
& 0.187 $\pm$ 0.055 & +0.071 $\pm$ 0.038 & \textbf{0.845 $\pm$ 0.039}
& 0.092 $\pm$ 0.023 & -0.002 $\pm$ 0.014 & \textbf{0.934 $\pm$ 0.044} \\

+ $\mathcal{L}_{\mathrm{corr}}$
& 0.262 $\pm$ 0.048 & +0.103 $\pm$ 0.027 & 0.811 $\pm$ 0.052
& 0.215 $\pm$ 0.070 & +0.099 $\pm$ 0.034 & 0.805 $\pm$ 0.043
& 0.143 $\pm$ 0.039 & +0.049 $\pm$ 0.022 & 0.869 $\pm$ 0.020 \\

\rowcolor{black!8}
\textbf{Ours}
& \textbf{0.271 $\pm$ 0.042} & \textbf{+0.112 $\pm$ 0.015} & 0.787 $\pm$ 0.041
& \textbf{0.250 $\pm$ 0.069} & \textbf{+0.134 $\pm$ 0.042} & 0.685 $\pm$ 0.017
& \textbf{0.144 $\pm$ 0.040} & \textbf{+0.050 $\pm$ 0.023} & 0.865 $\pm$ 0.026 \\
\bottomrule
\end{tabular}%
}
\end{table*}

\section{METHOD}
\subsection{Dataset and Experimental Protocol}
We use the 200-concept THINGS-EEG2 test partition, comprising one image per concept and 80 repetitions from each of ten participants. EEG was recorded from 63 channels at 250 Hz, with epochs beginning at $-$0.2 s. In each of five concept-disjoint folds, 120 concepts train the adapter, 40 select the checkpoint, and 40 are reserved for testing. The 200-concept pool is thus repartitioned rather than held out in its entirety. This evaluation is intentionally restricted to the 200-concept subset with repeated EEG measurements rather than the much larger THINGS image collection. Each evaluation concept is unseen by the adapter within its fold, but no claim is made that its image was absent from visual backbone pretraining.

All EEG scaling and principal component analysis (PCA) parameters are fitted on training concepts only and then applied unchanged to validation and test concepts. Since concept identity is the splitting unit, no image repetitions or training similarity pairs have a held-out endpoint. This avoids leakage from splitting individual similarity matrix entries, which could otherwise share concepts across subsets. The main comparison uses final visual features and seed zero, with fold indices and selected checkpoints retained for reproducibility. Validation concepts are excluded from training, and test EEG is accessed only after model selection.

\subsection{Fixed Representations and Adaptation}
Frozen CLIP ViT-B/16, SigLIP, and DINOv3 ViT-B/16 provide cached embeddings $v_i=f(I_i)$~\cite{radford2021clip,zhai2023sigmoid,simeoni2025dinov3}. DINOv3 uses 16-pixel patches and is distilled from a larger self-supervised teacher, enabling a descriptive comparison across pretraining regimes rather than a controlled isolation of training objectives. Only a residual bottleneck adapter $g_\theta$ is trained (approximately one million parameters for CLIP), without backbone gradients. All encoders follow the same concept-disjoint protocol. With $\nu(x)=x/\|x\|_2$, visual embeddings and EEG prototypes are
\begin{align}
 z_i&=\nu(v_i+g_\theta(v_i)),\label{eq:adapter}\\
 e_i&=\nu(P_\train(S_\train(p_i))),\label{eq:eeg}
\end{align}
where $p_i$ averages repeated EEG responses, and $S_\train$ and $P_\train$ are training-fitted standardization and PCA. These transformations and the backbone remain fixed. Per-concept averaging stabilizes similarity estimates but removes trial-level variability. The learned transformation is shared across images rather than assigning a trainable vector to each concept. Within-modality similarities allow different feature dimensions. Neither a class-label objective nor EEG input is needed at inference.

\subsection{Geometry Objectives}
Let $K^A$, $K^E$, and $K^F$ denote cosine-similarity matrices for adapted visual, EEG, and frozen visual features. The operator $u_\mathcal{S}(K)$ extracts unique off-diagonal pairs within concept subset $\mathcal{S}$. With $a=u_\train(K^A)$, $b=u_\train(K^E)$, and $m=|a|=7{,}140$, we compare
\begin{align}
 \mathcal{L}_{\mathrm{MSE}}&=\|a-b\|_2^2/m,\label{eq:mse}\\
 \mathcal{L}_{\mathrm{corr}}&=1-\corr(a,b),\label{eq:corr}\\
 \mathcal{L}_{\mathrm{both}}&=\mathcal{L}_{\mathrm{MSE}}+\alpha\mathcal{L}_{\mathrm{corr}}.\label{eq:both}
\end{align}
All three objectives include embedding preservation:
\begin{align}
 \pres &= \frac{1}{n}\sum_{i=1}^{n}
 (1-\cos(z_i,z_i^{(0)})),\label{eq:pres}\\
 \mathcal{L} &= \mathcal{L}_{\mathrm{geo}}
 +\lambda_{\mathrm{pres}}\pres,\label{eq:total}
\end{align}
where $z_i^{(0)}=\nu(v_i)$, $n=120$, $\mathcal{L}_{\mathrm{geo}}$ is one of the three objectives, and $\alpha=\lambda_{\mathrm{pres}}=1.0$.

Mean squared error (MSE) matches numerical similarities by constraining scale and offset, whereas correlation favors relative concept-pair structure and is invariant to positive affine transformations. Combining them imposes both constraints.

The preservation term discourages excessive changes to frozen features; its optimized penalty is distinct from the held-out geometry-preservation score. Since pairwise geometry is invariant under common orthogonal transformations, the geometry loss does not identify a unique correspondence between visual and EEG feature coordinates. Only training concepts contribute gradients, not the validation and test portions of the stored full similarity matrix.

\subsection{Evaluation Protocol}
For a held-out subset $\mathcal{S}$, we compute
\begin{equation}
 \rsa_\mathcal{S}(K^A,K^E)=
 \spear\!\left(u_\mathcal{S}(K^A),u_\mathcal{S}(K^E)\right),
 \label{eq:rsa}
\end{equation}
where $\spear$ is Spearman correlation. Each test fold contains 40 concepts, yielding $\binom{40}{2}=$ 780 unique pairs. We report changes in RSA relative to the frozen baseline. Geometry preservation is measured by Spearman correlation between frozen and adapted visual similarities on test concepts.

\begin{figure}[t]
\centering
\paperfigure{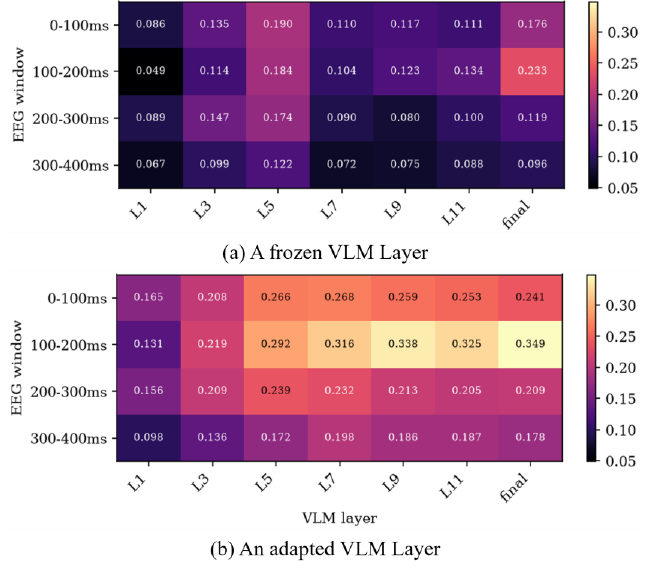}{0.85\columnwidth}
\caption{Fold-mean change in test Spearman RSA after EEG supervision, indexed by EEG window and frozen VLM feature layer. Separate adapters are fitted for the layer analysis.}
\label{fig:delta}
\end{figure}

Separate CLIP adapters evaluate visual layers and EEG time windows, as illustrated in Fig.~\ref{fig:delta}. For the concept-correspondence control, EEG assignments are independently permuted within training and validation concepts. The combined loss uses permuted training geometry, checkpoints are selected using permuted validation geometry, and test RSA is evaluated against correct EEG assignments. Concept splits, visual features, and evaluation metrics remain fixed.

\section{EXPERIMENTAL RESULTS}
\subsection{Backbone Comparison}
Table~\ref{tab:loss} reports test RSA across five concept folds. The combined objective improves CLIP from 0.159 to 0.271 (+0.112), SigLIP from 0.116 to 0.250 (+0.134), and DINOv3 from 0.094 to 0.144 (+0.050). CLIP gains range from +0.098 to +0.136. Both CLIP and DINOv3 improve in every fold, showing that gains are not confined to a particular split. Self-supervised representations also benefit from EEG supervision, although effectiveness varies across backbones.

\subsection{Effect of Alignment Objectives}
For CLIP, MSE and correlation yield RSA of 0.196 and 0.262, respectively, and their combination reaches 0.271. Correlation contributes most of the improvement, while the combined objective achieves the highest mean RSA. SigLIP likewise reaches 0.250 with both losses. For DINOv3, MSE yields 0.092 $\pm$ 0.023, a decrease of 0.002 $\pm$ 0.014, whereas correlation reaches 0.143 $\pm$ 0.039 (+0.049 $\pm$ 0.022), nearly matching the combined objective. Under the combined loss, geometry preservation decreases to 0.787 for CLIP, 0.685 for SigLIP, and 0.865 $\pm$ 0.026 for DINOv3. MSE generally preserves more original geometry but achieves weaker EEG alignment, revealing a trade-off.

\begin{figure}[t]
\centering
\paperfigure{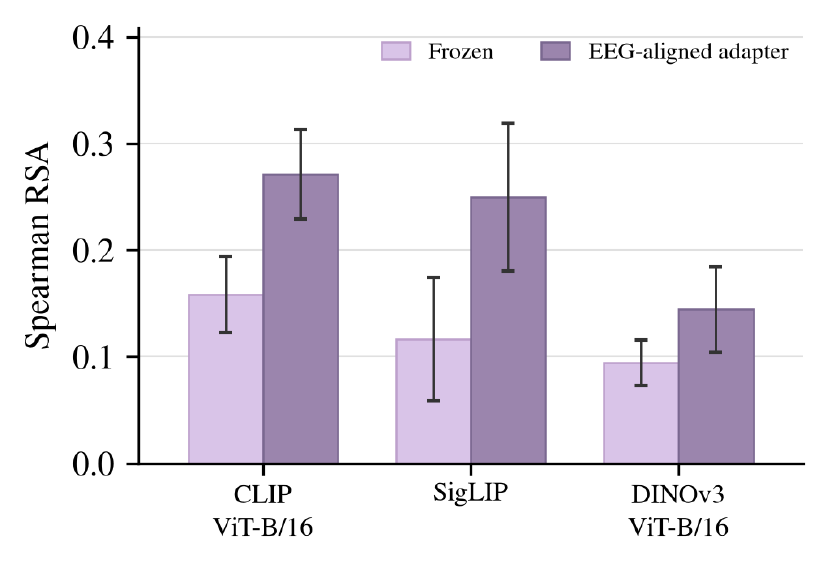}{0.85\columnwidth}
\caption{Test-concept Spearman RSA for frozen visual encoders versus EEG-aligned adapters across CLIP ViT-B/16, SigLIP, and DINOv3 ViT-B/16. Bars represent the mean, and error bars indicate the standard deviation across five concept-level cross-validation folds. Adapters were trained using the combined MSE and correlation objective.}
\label{fig:validation}
\end{figure}

\subsection{Concept Correspondence Control}
Under permuted training and validation assignments, CLIP test $\Delta$RSA decreases from +0.112 $\pm$ 0.015 to +0.007 $\pm$ 0.033, and DINOv3 from +0.050 $\pm$ 0.023 to +0.002 $\pm$ 0.028. CLIP geometry preservation is 0.75 under permutation versus 0.79 with correct supervision, with permuted fold scores ranging from 0.46 to 0.93. With concept splits and visual features fixed, the control isolates correspondence within training and model selection. Modifying visual geometry alone therefore does not consistently improve held-out neural alignment.

\subsection{Temporal and Layerwise Analysis}
Independent CLIP adapters are evaluated at L1, L3, L5, L7, L9, L11, and the final embedding across four EEG windows spanning 0 to 400 ms in 100 ms intervals. Fig.~\ref{fig:delta} shows positive RSA gains across all 28 combinations, ranging from +0.030 to +0.215, with the largest improvements concentrated between 100 and 200 ms. Within this window, L9 and L7 achieve gains of +0.215 and +0.212, respectively, exceeding the final embedding at +0.116. DINOv3 also reaches its highest adapted RSA in the same EEG window, suggesting a similar temporal trend. These findings highlight the influence of visual representations and EEG time windows on neural alignment without implying direct correspondence between transformer layers and cortical processing stages.

\subsection{Training Configuration and Model Selection}
All encoders and losses use AdamW with a learning rate of $10^{-3}$ and weight decay of $10^{-4}$. Each fold uses one batch of 120 concepts (all 7,140 training pairs). Training runs for up to 300 epochs, with early stopping after 100 epochs without validation RSA improvement.

For each backbone and fold, the checkpoint with the highest validation RSA is selected independently of test performance. Replacing test EEG with noise leaves training and checkpoint selection unchanged, confirming that test EEG does not influence either procedure.

\section{DISCUSSION AND LIMITATIONS}
EEG relational supervision improves visual alignment for held-out concepts, with gains varying across backbones. The improvement observed for DINOv3 suggests that EEG supervision can also benefit self-supervised visual representations. However, DINOv3 remains below CLIP and SigLIP while preserving more of its original geometry. Differences in pretraining objectives, data, and architectures prevent attributing these gaps solely to language supervision. The use of one image per concept prevents evaluation of exemplar invariance. Moreover, the five folds separate concepts rather than participants, and their overlapping training sets do not establish generalization across subjects. Evaluation with multiple exemplars and independent participants is therefore necessary.

RSA depends on EEG preprocessing and neural reliability, while geometry preservation does not establish retained recognition performance or image--text alignment. The concept-permutation control supports a role for correct EEG correspondence, although it tests the joint training and checkpoint-selection procedure rather than isolating the training objective. Noise ceilings and repeated split seeds would further assess neural reliability and robustness. Paired statistical comparisons are also needed to establish differences between objectives. Finally, layerwise and temporal peaks are descriptive findings rather than criteria for test-based model selection.

\section{CONCLUSION}
This study examined whether EEG relational supervision can reshape frozen visual representations for unseen concepts. Using lightweight adapters and concept-disjoint evaluation, the combined objective improves test RSA from 0.159 to 0.271 for CLIP, 0.116 to 0.250 for SigLIP, and 0.094 to 0.144 for DINOv3. Correlation-based supervision drives most gains, with CLIP and SigLIP outperforming DINOv3 at the cost of greater changes to pretrained visual geometry. For CLIP, the largest layerwise gain occurs at L9 within 100--200 ms, highlighting the value of intermediate representations. Permutation controls reduce mean RSA gains to near zero, supporting the importance of correct concept correspondence. Overall, EEG-related similarity structure transfers to unseen concept/image pairs without requiring EEG at inference. Future work will examine generalization across participants and image exemplars, alongside downstream visual performance.

\bibliographystyle{IEEEtran}
\bibliography{references}
\end{document}